\documentclass[10pt]{article}
\usepackage[T1]{fontenc}
\usepackage[utf8]{inputenc}
\IfFileExists{lmodern.sty}{\usepackage{lmodern}}{}
\usepackage{mathpazo}
\usepackage[scaled=0.92]{helvet}
\usepackage[letterpaper,hmargin=0.75in,vmargin=0.9in,headheight=14pt,columnsep=0.28in]{geometry}
\usepackage{amsmath,amssymb,bm,booktabs,array,graphicx,microtype,tabularx,colortbl,enumitem}
\usepackage[table]{xcolor}
\usepackage[font=small,labelfont={bf,sf},labelsep=period]{caption}
\usepackage{placeins,titlesec,fancyhdr,float}
\usepackage[most]{tcolorbox}
\usepackage[numbers,sort&compress]{natbib}
\usepackage{hyperref}

\definecolor{surma}{HTML}{0B7A75}
\definecolor{ink}{HTML}{1F2933}
\definecolor{muted}{HTML}{6B7785}
\definecolor{navy}{HTML}{2A5B84}
\definecolor{wash}{HTML}{F1F7F6}
\definecolor{fill}{HTML}{F5F6F8}
\definecolor{rule}{HTML}{C9CED6}

\hypersetup{colorlinks=true,linkcolor=navy,citecolor=navy,urlcolor=navy,
 pdftitle={SURMA-Flow: A Deep Learning Rectified-Flow Rainfall Prior with Gauge and Satellite Guidance for 5-km Daily Analysis over Bangladesh},
 pdfauthor={Abdullah A. Fahad, Mizanur Rahman, Torikul Islam Sanjid, Soelem Aafnan Bhuiyan, Md Jamal Uddin Khan}}
\graphicspath{{figures/}}

\titleformat{\section}{\sffamily\Large\bfseries\color{navy}}{\thesection}{0.7em}{}
\titleformat{\subsection}{\sffamily\large\bfseries\color{ink}}{\thesubsection}{0.6em}{}
\titleformat{\paragraph}[runin]{\sffamily\bfseries\color{surma}}{}{0em}{}[.]
\titlespacing*{\section}{0pt}{1.4em}{0.5em}
\titlespacing*{\subsection}{0pt}{1.0em}{0.3em}
\setlist{leftmargin=1.3em,itemsep=0.15em,topsep=0.25em}

\newcommand{\mmday}{\mathrm{mm\,day^{-1}}}
\newcommand{\E}{\mathbb{E}}
\newcommand{\surma}{SURMA-Flow}
\newcommand{\code}[1]{{\small\nolinkurl{#1}}}
\newcommand{\best}{\rowcolor{wash}}
\newcommand{\rev}[1]{#1}
\begin{document}
\thispagestyle{empty}
\enlargethispage{2\baselineskip}

% =====================================================================
% TITLE BLOCK
% =====================================================================
\noindent{\color{surma}\rule{\textwidth}{2.2pt}}\par\vspace{0.35em}
\noindent{\sffamily\bfseries\fontsize{16.5}{20}\selectfont\color{ink}
SURMA-Flow: A Deep Learning Rectified-Flow Rainfall Prior with Gauge and Satellite Guidance
for 5-km Daily Analysis over Bangladesh\par}
\vspace{0.35em}
\noindent{\sffamily\large Abdullah A. Fahad\textsuperscript{1,2,*}, Mizanur Rahman\textsuperscript{3}, Torikul Islam Sanjid\textsuperscript{4},\\
\mbox{Soelem Aafnan Bhuiyan\textsuperscript{1,6}}, \mbox{Md Jamal Uddin Khan\textsuperscript{5}}}\par\vspace{0.18em}
\noindent{\sffamily\small\color{muted}\textsuperscript{1}GMAO, NASA Goddard Space Flight Center, Greenbelt, Maryland, USA\\
\textsuperscript{2}ESSIC, University of Maryland College Park, College Park, Maryland, USA\\
\textsuperscript{3}Computing and Mathematical Science, University of Greenwich\\
\textsuperscript{4}Department of Physics, Shahjalal University of Science and Technology, Sylhet, Bangladesh\\
\textsuperscript{5}LEGOS, IRD, Toulouse, France\\
\textsuperscript{6}Goddard Earth Sciences Technology and Research (GESTAR) II, Baltimore, Maryland, USA\\
\textsuperscript{*}Corresponding author: \href{mailto:a.fahad@nasa.gov}{a.fahad@nasa.gov}; \href{mailto:afahadabdullah@gmail.com}{afahadabdullah@gmail.com}
\enspace\textbullet\enspace ORCID \href{https://orcid.org/0000-0001-8238-8739}{0000-0001-8238-8739}
}\par
\vspace{0.35em}

\begin{tcolorbox}[enhanced,colback=wash,colframe=surma,boxrule=0pt,leftrule=3pt,arc=0pt,
 left=9pt,right=9pt,top=3.5pt,bottom=3.5pt,fontupper=\small]
{\sffamily\bfseries\color{surma}What this paper delivers}
\begin{itemize}[itemsep=0.01em,topsep=0.08em]
\item \textbf{A method.} \surma{}: a conditional rectified-flow prior for $0.05^\circ$ daily rainfall,
 trained once on 1981--2018 data, with rain gauges and satellite rainfall assimilated \emph{at sampling
 time}. The assimilated gauges and satellite data are not used in training, so the observing network can
 change without retraining.
\item \textbf{Physically consistent observation guidance.} Point and area-mean operators act on rainfall
 in physical units; two national gauge networks and IMERG are assimilated jointly through a robust
 likelihood and an exact score-to-velocity conversion.
\item \textbf{A product prototype.} A 30-member, $0.05^\circ$ daily ensemble analysis for 520 wet-season
 days (May--September 2021--2023, May--June 2024).
\item \textbf{Better than existing products at gauges it never saw.} Over 29,401 withheld station-days at
 132 gauges, daily RMSE is 17.1~$\mmday$: 12\% below native $0.1^\circ$ IMERG, 28\% below CPC and 30\% below CHIRPS;
 MAE is 13--36\% lower, and every gain is significant. \surma{} has the lowest RMSE at 110 of 132
 gauges, in each of the four years, and for monthly and seasonal means. Its ensemble is also far more
 informative than direct interpolation of the same gauges (CRPS 33\% lower).
\item \textbf{Verified where it has no gauge.} The verification gauges are deliberately excluded
 from \surma{}, but nothing excludes them from the other products: CPC is built from gauge reports,
 CHIRPS blends in station data and IMERG is gauge-adjusted.
\item \textbf{A large, stable gain from assimilation.} Relative to its own prior, fair CRPS falls 28.6\%,
 RMSE 17.9\%, and a $+7.7$~$\mmday$ wet bias is removed; the gain holds in every year
 (CRPS $-25$ to $-33$\%) and in all 16 scored months.
\item \textbf{Stated limits.} The ensemble is under-dispersive (90\% intervals cover 72.7\%) and rain above
 $25$~$\mmday$ is underestimated, as it is in every product compared.
\end{itemize}
\end{tcolorbox}

\vspace{0.2em}
\noindent{\sffamily\bfseries\color{navy}Abstract}\par\vspace{0.1em}
\noindent
Daily rainfall analyses for Bangladesh must reconcile coarse gauge analyses, satellite retrievals and
two uneven national gauge networks. \surma{} (Score-guided Unified Rainfall Modeling and Assimilation
with Rectified Flow) separates a learned rainfall prior from observation assimilation. The prior is a conditional rectified-flow U-Net trained on
1981--2018 CHIRPS fields given CPC precipitation, ERA5 atmospheric state, terrain and season. At
analysis time the weights are frozen and each sampling step is nudged by a joint likelihood of
Bangladesh Meteorological Department (BMD) and Bangladesh Water Development Board (BWDB) gauges and
$0.4^\circ$ IMERG area means, producing 30-member ensembles on a $0.05^\circ$ grid. We evaluate the
whole generated test archive, 489 dates in the 2021--2024 wet seasons, at 132 gauges withheld from
assimilation (29,401 station-days). Assimilation reduces fair continuous ranked probability score from
8.77 to 6.26~$\mmday$ and RMSE from 20.8 to 17.1~$\mmday$. On identical station-days the analysis
RMSE is 12\%, 28\% and 30\% lower than native $0.1^\circ$ IMERG, same-day CPC and CHIRPS, and it is the most accurate
estimate at 83\% of gauges, in every year, and for monthly and seasonal means; its ensemble is also
more informative than direct interpolation of the assimilated gauges (CRPS 33\% lower). The verification gauges are
excluded only from \surma{}: CPC, CHIRPS and IMERG all use gauge data and may already contain them. The ensemble is too narrow (72.7\% coverage of a nominal 90\% interval)
and heavy rain is underestimated, as in all the products compared.

\twocolumn\raggedbottom

% =====================================================================
\section{Introduction}
% =====================================================================
Bangladesh receives most of its rainfall between May and September, and flood forecasting,
agriculture and water management all depend on knowing how much rain fell, where, and with what
uncertainty. The need is growing. Flood-causing one-day extremes ($>150$~$\mmday$) quadrupled
between 1950 and 2021 over western Meghalaya, which drains into north-east Bangladesh, and over the
south-east coast, and are projected to become more frequent still \citep{fahad2024}.
Fahad et al.\ \citep{fahad2022} showed that Bay of Bengal moisture is carried inland by the
low-level jet and converges near the surrounding mountains. Their climate-model experiments
linked improved monsoon rainfall to better-resolved topography and a more realistic sea-surface
temperature forcing, which strengthened moisture transport. Together, these studies connect
flood-relevant extremes to local terrain and the larger-scale moisture supply. Tracking them
requires a daily rainfall record that resolves local gradients, is anchored to gauges, and
represents uncertainty. Three kinds of information are available every day and none is sufficient alone.
Gauge-only analyses such as CPC Unified \citep{cpc} are anchored to measurements but are coarse
($0.5^\circ$). Satellite products such as IMERG \citep{huffman2023} and CHIRPS \citep{funk2015} are
spatially complete and blend satellite estimates with gauge information, but do not resolve all
local rainfall variability. The two
national networks, BMD and BWDB, are accurate at a point but leave most of the country unobserved on
any given day. Existing gridded products also provide a single deterministic field, so users cannot
tell where the estimate is well constrained.

Generative data assimilation offers a way to combine these sources. A generative model learns the
distribution of plausible fine-scale fields; observations then select among them through an explicit
likelihood. Score-based data assimilation formalised this for diffusion models \citep{rozet2023}, and
Manshausen et al.\ \citep{manshausen2025} showed that sparse weather stations can be assimilated at
kilometre scale into a diffusion prior, verifying at stations left out of the assimilation. That work
also drew attention to ensemble under-dispersion, which we examine here.

Flow matching has also been developed for assimilation. FlowDAS learns stochastic state
transitions and incorporates observations through guidance during generation \citep{chen2025flowdas}.
The ensemble flow filter (EnFF) instead estimates flow velocities from an ensemble without neural
network training, using Monte Carlo estimation and localised observation guidance
\citep{transue2026}. For weather-scale analyses, FlowDA fine-tunes the Aurora foundation model with
flow matching and a SetConv embedding of observations \citep{cheng2026flowda}.
The recent Flow Ensemble Filter (FlowEF) preprint learns a nonlinear analysis update conditioned
on a classical filter's forecast and analysis ensembles and the current observations
\citep{chen2026flowef}. These works establish flow-based sampling as a broader DA approach and
motivate its application to rainfall with distinct point and area-mean observation operators.

We bring this idea to daily rainfall in \surma{}: Score-guided Unified Rainfall Modeling and
Assimilation with Rectified Flow. In one sentence, it is a generative model that learns what
fine-scale rainfall over Bangladesh looks like given the large-scale weather, and then, each day,
draws an ensemble of rainfall fields that agree with that day's gauge and satellite observations.
Here we combine three design choices. First, the prior is \emph{conditional}: it
is told the large-scale state (coarse rainfall and atmospheric predictors), so observations only need
to correct what the predictors leave unresolved. Second, the prior is a rectified flow
\citep{liu2023,lipman2023}, whose straight noise-to-data path gives a closed-form link between an
observation likelihood and the sampling velocity. Third, gauges and a satellite area-mean product are
assimilated together, each through an operator defined on rainfall in physical units.

\begin{figure*}[!t]
\centering\includegraphics[width=\textwidth]{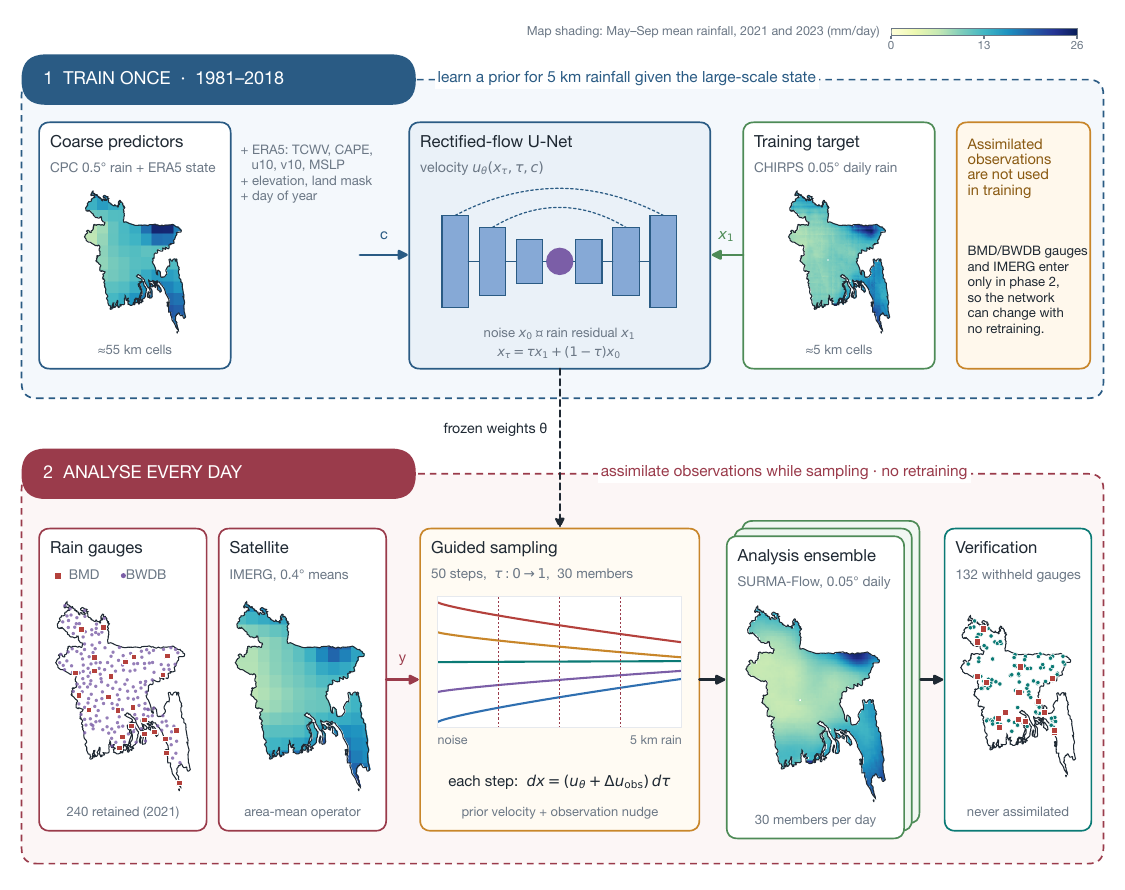}
\caption{\surma{} in two phases. \textbf{Phase 1} trains a rectified-flow U-Net to generate
$0.05^\circ$ CHIRPS rainfall from coarse predictors; BMD, BWDB and IMERG observations are not used
(CHIRPS and CPC are themselves partly derived from gauges).
\textbf{Phase 2} runs daily with frozen weights: 50 sampling steps carry 30 noise draws to rainfall
fields, and each step adds an observation term computed from gauge super-observations and IMERG
$0.4^\circ$ means. Switching the observation term off gives the \emph{background} (prior) ensemble;
switching it on gives the \emph{analysis}. Verification uses 132 gauges withheld from assimilation.
Shaded maps show May--September mean rainfall for 2021 and 2023 from the corresponding source. The
gauge panel shows the 240 gauges retained for assimilation in 2021; the other periods are similar
(Fig.~\ref{fig:network}).}
\label{fig:workflow}
\end{figure*}

\paragraph{Contributions}
\begin{enumerate}[label=(\roman*),itemsep=0.1em]
\item A two-phase design (Fig.~\ref{fig:workflow}) in which the gauge and satellite observations
 that are assimilated play no part in training. Observing-system changes (new gauges, a new IMERG version) require no retraining.
\item A residual formulation that learns the fine-scale departure from CPC in square-root rainfall
 space, with weak block-mean penalties that keep rainfall magnitudes consistent at coarse scale.
\item Physical-space observation operators, a time-dependent observation variance, robust (Huber)
 likelihoods and a spatially spread gauge gradient, combined in a single guided sampler.
\item An evaluation over the entire generated test archive at withheld gauges, with matched
 comparisons against CHIRPS, IMERG and CPC, and an explicit account of where the method falls short.
\end{enumerate}

\noindent Section~\ref{sec:methods} describes the method, Section~\ref{sec:data} the data and
evaluation design, Section~\ref{sec:results} the results, and Section~\ref{sec:discussion} their
implications and limits.

% =====================================================================
\section{The SURMA-Flow method}\label{sec:methods}
% =====================================================================

\subsection{A conditional prior for fine-scale rainfall}
Let $P$ be daily rainfall on the $0.05^\circ$ grid and $B$ the CPC analysis interpolated to it.
Rainfall is transformed by a standardised square root, and the network models the residual from CPC:
\begin{equation}
\begin{aligned}
 T(P)&=\frac{\sqrt{\max(P,0)}-\mu_P}{\sigma_P},\quad
 \bm x_1=\frac{T(P)-T(B)-\mu_r}{\sigma_r},\\
 P&=\mathcal D_B(\bm x_1)=T^{-1}\!\left(\sigma_r\bm x_1+\mu_r+T(B)\right).
\end{aligned}
 \label{eq:residual}
\end{equation}
Here $T^{-1}(z)=[\max(\sigma_Pz+\mu_P,0)]^2$, so decoded rainfall is non-negative. The conditioning
stack $\bm c$ contains CPC precipitation and its coverage mask, ERA5 \citep{hersbach2020} total column water vapour, CAPE,
10-m winds and mean sea-level pressure, static terrain fields and day-of-year encodings, injected at
every U-Net resolution.

For noise $\bm x_0\sim\mathcal N(\bm 0,\bm I)$ and $\tau\in(0,1)$, rectified flow uses the straight path
$\bm x_\tau=\tau\bm x_1+(1-\tau)\bm x_0$ and trains a velocity network
$\bm u_\theta(\bm x_\tau,\tau,\bm c)$ to regress $\bm x_1-\bm x_0$ with a valid-cell masked
mean-square loss $\mathcal L_{\rm FM}$. A clean-state estimate is available at any step,
\begin{equation}
 \widehat{\bm x}_1=\bm x_\tau+(1-\tau)\bm u_\theta ,
 \label{eq:clean}
\end{equation}
and two weak smooth-$L_1$ penalties on $10\times10$ block means $A_{10}$ of the decoded field
$\widehat P=\mathcal D_B(\widehat{\bm x}_1)$ keep magnitudes consistent with CHIRPS and CPC:
\begin{equation}
\begin{aligned}
 \mathcal L=\mathcal L_{\rm FM}
 &+0.10\,\ell\!\left(T(A_{10}\widehat P),T(A_{10}P_{\rm CHIRPS})\right)\\
 &+0.02\,\ell\!\left(T(A_{10}\widehat P),T(A_{10}B)\right).
\end{aligned}
 \label{eq:coarse}
\end{equation}
Training oversamples wet days and wet crops (Appendix~\ref{app:training}). Integrating
$d\bm x_\tau/d\tau=\bm u_\theta$ from noise gives the \emph{background} ensemble: a generative
downscaling of the predictors, not raw CPC. Because the target is CHIRPS, the prior is a distribution
of CHIRPS-like fields. BMD, BWDB and IMERG never enter its training; CHIRPS and CPC are themselves
partly gauge-derived, so the prior is not free of observational information.

\begin{table}[!t]
\centering\small
\caption{\surma{} configuration at a glance. Full settings are in Appendices~\ref{app:training}
and~\ref{app:contract}.}
\label{tab:config}
\setlength{\tabcolsep}{3pt}\footnotesize
\begin{tabularx}{\columnwidth}{@{}l X@{}}
\toprule
\multicolumn{2}{@{}l}{\textit{Prior (trained once)}}\\
Target & CHIRPS daily rain, $0.05^\circ$, as a residual from CPC in square-root space\\
Inputs & CPC rain ($0.5^\circ$); ERA5 TCWV, CAPE, 10-m winds, MSLP ($0.25^\circ$); terrain; day of year\\
Network & U-Net, width 96, four levels $(1,2,3,4)$, attention at $16^2$ and $32^2$\\
Training & 1981--2018; validation 2019--2020; \rev{epoch 95, EMA weights}\\
\midrule
\multicolumn{2}{@{}l}{\textit{Analysis (every day)}}\\
Grid & $128\times128$ cells at $0.05^\circ$, $87.6$--$94.0^\circ$E, $20.3$--$26.7^\circ$N\\
Gauges & BMD + BWDB, about 240 per period, clustered on a $0.25^\circ$ mesh\\
Satellite & IMERG V07B, $0.4^\circ$ area means\\
Sampler & 50 Heun steps, 2 correctors, Huber $\delta=3$\\
Output & 30 members per day\\
Test period & 2021--2024 wet seasons, 489 scored days\\
\bottomrule
\end{tabularx}
\end{table}

\subsection{Observation operators in physical units}
Observations are compared with the model in the space where they are measured. For a physical
operator $h$, the transformed-space operator is
\begin{equation}
 \mathcal H(\bm x)=T\!\left[h\!\left(\mathcal D_B(\bm x)\right)\right]:
 \label{eq:operator}
\end{equation}
rainfall is decoded to $\mmday$, sampled or averaged, and only then transformed. Averaging
square-root rainfall instead would define a different, biased operator because $T$ is nonlinear.

\paragraph{Gauges} $h_g$ is bilinear interpolation at station coordinates. The combined BMD and BWDB
network is dense and uneven, so assimilated gauges are grouped on a $0.25^\circ$ mesh: cells with
several gauges contribute one daily mean at their centroid (a \emph{super-observation}); singletons
keep their own record. Withheld gauges are removed before grouping.

\paragraph{Satellite} IMERG is assimilated as means over $8\times8$ fine cells ($0.4^\circ$), all
footprints retained, with spatially correlated perturbations. No IMERG bias correction is applied.

\subsection{Guided sampling}
The target is the posterior $p(\bm x_1\mid\bm c,\bm y)\propto p_\theta(\bm x_1\mid\bm c)\,p(\bm y\mid\bm x_1)$.
At a noisy state the likelihood is evaluated at $\widehat{\bm x}_1$ with a variance that is inflated
early in the trajectory, when $\widehat{\bm x}_1$ is still uncertain. For observation $j$ of stream $k$,
\begin{equation}
\begin{aligned}
 V_{kj}(\tau)&=R_{kj}+\gamma_k\frac{(1-\tau)^2}{\tau^2},\\
 a_{kj}&=\frac{y_{kj}-\mathcal H_{kj}(\widehat{\bm x}_1)}{\sqrt{V_{kj}(\tau)}},\qquad
 L_k=-\sum_{j}\rho_\delta(a_{kj}),
\end{aligned}
 \label{eq:variance}
\end{equation}
where $\rho_\delta$ is the Huber function with $\delta=3$, which limits the pull of gross outliers.
For the straight path the prior score and velocity are related exactly
(Appendix~\ref{app:derivation}), so a score increment $\bm g$ becomes a velocity increment
$[(1-\tau)/\tau]\,\bm g$. The guided velocity is
\begin{equation}
 \widetilde{\bm u}_\theta=\bm u_\theta+\frac{1-\tau}{\tau}\,
 \operatorname{clip}\!\left[K_6*\nabla_{\bm x_\tau}L_g+\nabla_{\bm x_\tau}L_s\right],
 \label{eq:guided}
\end{equation}
where $L_g$ and $L_s$ are the gauge and satellite terms and $K_6$ is a mask-aware Gaussian kernel of
six fine cells ($\approx$30~km) that spreads each gauge's influence to its neighbourhood. Sampling
uses 50 Heun steps and two Langevin correctors per level, 30 members, $\gamma_g=0.01$ and
$\gamma_s=0.001$; each member assimilates its own perturbed observations. Unmerged BWDB records carry
four times the gauge error variance. The clean-state approximation, robust loss and gradient
spreading make this an approximate posterior sampler; settings are listed in
Appendix~\ref{app:contract}.

\subsection{Relation to existing generative assimilation}
Table~\ref{tab:products_overview} places \surma{} beside the rainfall products evaluated here.
Manshausen et al.\ \citep{manshausen2025} provide a direct precedent for sparse-station
assimilation into a learned weather prior. FlowDAS \citep{chen2025flowdas} and EnFF
\citep{transue2026} address sequential state estimation with learned transitions and
ensemble-based forecast distributions, respectively. FlowDA \citep{cheng2026flowda} and FlowEF
\citep{chen2026flowef} learn observation-conditioned analysis updates. Learned observation
embeddings can accommodate varying station availability; changing an observing network does
not universally require retraining.

\surma{} builds a daily rainfall analysis from a prior conditioned on coarse rainfall and
atmospheric predictors, without propagating the preceding analysis through a dynamical model.
Its assimilated gauges and satellite data enter through explicit physical-unit likelihood
operators at inference time. The contribution is the combination of a CPC-residual rainfall
prior, rectified-flow guidance (Eq.~\eqref{eq:guided}), point and area-mean constraints, and
verification at withheld national gauges. Conditional priors, flow-based guidance and ensemble
output already occur in earlier work; none is claimed here as a general methodological first.
The flow-based methods above were not run as benchmarks in this study, so their published
performance does not establish a relative accuracy or computational advantage for \surma{}.

\begin{table*}[!t]
\centering\small
\caption{\surma{} and the existing rainfall products used for comparison. The last column states
whether the gauges used for verification can be among each product's inputs. Only \surma{} excludes them from its own observations (Section~\ref{sec:independence}).}
\label{tab:products_overview}
\begin{tabularx}{\textwidth}{@{}l l X l l X@{}}
\toprule
Product & Grid & Information content & Uncertainty & Role here & Withheld gauges among its inputs?\\
\midrule
CPC Unified \citep{cpc} & $0.5^\circ$ & Gauge-only interpolation & none & conditioning & Possible: built directly from gauge reports\\
CHIRPS \citep{funk2015} & $0.05^\circ$ & Infrared estimates blended with stations & none & training target & Possible: blends available station records\\
IMERG V07B \citep{huffman2023} & $0.1^\circ$ & Multi-satellite, gauge-adjusted & none & assimilated ($0.4^\circ$) & Indirectly: monthly gauge-analysis adjustment\\
\best \textbf{\surma{}} & $0.05^\circ$ & Learned prior + national gauges + IMERG & 30 members & this work & \textbf{No}: excluded from its likelihood\\
\bottomrule
\end{tabularx}
\end{table*}

% =====================================================================
\section{Data and evaluation design}\label{sec:data}
% =====================================================================
\subsection{Domain and data}
The analysis grid has $128\times128$ cells at $0.05^\circ$ ($87.6$--$94.0^\circ$E,
$20.3$--$26.7^\circ$N). The prior is trained on 1981--2018 and validated on 2019--2020; 2021--2025
are reserved for testing. All verification is restricted to Bangladesh's national boundary
(geoBoundaries ADM0 \citep{geoboundaries}): grid cells and gauges outside the polygon are excluded,
which removes one catalogue station (Appendix~\ref{app:mask}). For BMD reporting day $D$, gauge and
IMERG accumulations end at 03:00~UTC on $D$, and the CPC/ERA5 conditioning is dated $D-1$. The
deterministic CPC comparator is the original \emph{same-day} CPC field, not the lagged conditioning.

\subsection{Test period and withheld gauges}
We evaluate \emph{every} day of the generated test archive rather than a selected year
(Table~\ref{tab:coverage}). In each period about 20\% of gauges are withheld by a spatially
constrained split: co-located gauges are grouped within 5~km and withheld sites keep a retained neighbour nearby
(median distance 11--12~km; 239 of the 240 withheld site-periods are within 15~km and one is at
20~km). Each period has 239--241 retained and 59--61 withheld gauges (Fig.~\ref{fig:network}). Withheld reports enter neither the likelihood nor the super-observations.
May 2022 was used to choose the assimilation profile and is excluded in full. This leaves 489 dates,
132 withheld gauges and 29,401 station-days. \rev{Table~\ref{tab:coverage} summarises this archive
by calendar month, pooled over the scored years; every wet-season month is sampled in at least three
years.}

\begin{table*}[!t]
\centering\small
\caption{\rev{Test-period coverage by calendar month, pooled over all scored years (2021--2024). The
archive contains 520 generated days; May 2022 (31 days) is excluded because it was used to choose the
assimilation profile. Withheld gauges are those contributing at least one complete station-month;
station-months are the samples used for monthly-mean scores.}}
\label{tab:coverage}
\begin{tabular}{@{}llrrrr@{}}
\toprule
Month & Years scored & Scored days & Withheld gauges & Station-days & Station-months\\
\midrule
May & 2021, 2023, 2024 & 93 & 113 & 5,549 & 179\\
June & 2021--2024 & 120 & 132 & 7,200 & 240\\
July & 2021--2023 & 93 & 118 & 5,611 & 181\\
August & 2021--2023 & 93 & 118 & 5,611 & 181\\
September & 2021--2023 & 90 & 118 & 5,430 & 181\\
\midrule
\best All scored & 2021--2024 & 489 & 132 (union) & 29,401 & 962\\
\bottomrule
\end{tabular}
\end{table*}

\subsection{Scores}
All products are sampled at the withheld gauge coordinates and scored on identical station-days.
IMERG is compared at its native $0.1^\circ$ resolution; its $0.4^\circ$ area means remain the
assimilated observations.
Deterministic scores (RMSE, MAE, bias, correlation) use the ensemble mean in physical units for the
model and the product value otherwise. Probabilistic skill is the fair CRPS \citep{ferro2014}; spread/RMSE \citep{fortin2014} and
central 90\% interval coverage provide calibration diagnostics.
Monthly and seasonal scores compare means of daily values at each gauge. Definitions are given in
Appendix~\ref{app:scores}.

% =====================================================================
\section{Results}\label{sec:results}
% =====================================================================
\subsection{SURMA-Flow is more accurate than existing products at withheld gauges}\label{sec:products}
\begin{figure*}[!t]
\centering\includegraphics[width=\textwidth]{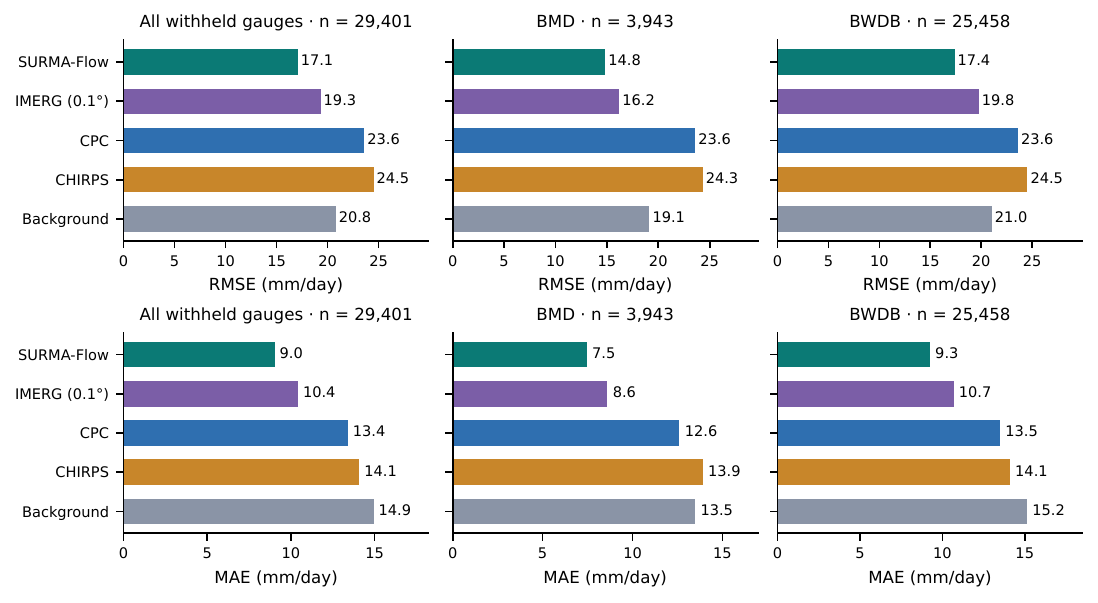}
\caption{Daily RMSE (top row) and MAE (bottom row) at withheld gauges for all gauges, BMD and BWDB
(left to right). Every bar in a panel uses the same station-days. IMERG is the native
$0.1^\circ$ product.}
\label{fig:products}
\end{figure*}

Table~\ref{tab:products} and Fig.~\ref{fig:products} give the headline comparison on the full test
archive. \surma{} has the lowest RMSE and MAE and the highest correlation of the five gridded
estimates. Its RMSE of 17.07~$\mmday$ is 11.6\% below IMERG, the strongest existing product, 27.7\%
below same-day CPC and 30.4\% below CHIRPS; MAE is lower by 13.4\%, 32.6\% and 35.9\%. The paired
day-block bootstrap puts every one of these gains well clear of zero: the RMSE gain is 2.25~$\mmday$
over native IMERG (95\% interval 1.79--2.75), 6.53 over CPC (5.43--7.91) and 7.44 over CHIRPS (6.67--8.25),
and the CPC and CHIRPS intervals still exclude zero after the archived six-comparison
adjustment. The native IMERG interval is pointwise and also excludes zero with 7-day blocks
(1.75--2.81~$\mmday$). \surma{} is also the
least biased ($-0.3$~$\mmday$ against $+1.4$ to $+3.0$) and tracks day-to-day variations best, with a
pooled correlation of 0.66 against 0.59 for IMERG, 0.36 for CPC and 0.31 for CHIRPS. The ranking is
the same in both networks: against BMD gauges RMSE is 14.8 versus 16.2~$\mmday$ for IMERG, and
against the far more numerous BWDB gauges 17.4 versus 19.8~$\mmday$. IMERG in this comparison is the
native $0.1^\circ$ product, scored on all 29,401 original matched station-days with no sample
attrition. \surma{} continues to assimilate $0.4^\circ$ IMERG block means.

\paragraph{\surma{} never sees the verification gauges; the other products may} The 132
verification gauges are removed from \surma{}'s likelihood and from its super-observations, so the
analysis at those locations is an out-of-sample estimate with respect to the national networks. No
such exclusion applies to the other products. CPC is an interpolation of gauge reports and nothing
else; CHIRPS blends station records into its satellite estimate; IMERG Final is adjusted to a
monthly gauge analysis. Any verification gauge that reports to the archives these products draw on
is therefore scored against a product that has already used it. \surma{} is more accurate than all
three regardless. Which individual gauges each product ingests could not be established
(Section~\ref{sec:independence}), so this is an asymmetry in the design of the comparison, not a
measured handicap.

\begin{table*}[!t]
\centering\small
\caption{Daily scores at 132 withheld gauges inside Bangladesh, 29,401 matched station-days, 489
dates in 2021--2024. Errors are in $\mmday$. The last column is the RMSE reduction achieved by
\surma{} relative to each row, with the 95\% interval of the paired gain in $\mmday$ (3-day blocks,
10,000 resamples).}
\label{tab:products}
\begin{tabular}{@{}lrrrrrl@{}}
\toprule
Estimate & RMSE & MAE & Bias & Pooled $r$ & Median gauge $r$ & \surma{} RMSE gain [95\% interval]\\
\midrule
\best \textbf{\surma{}} &\textbf{17.07}&\textbf{9.03}&$-0.32$&\textbf{0.66}&\textbf{0.67}&---\\
IMERG ($0.1^\circ$) &19.32&10.42&1.44&0.59&0.60&$11.6\%$ \enspace 2.25 [1.79, 2.75]\\
CPC (same day) &23.60&13.40&2.98&0.36&0.31&$27.7\%$ \enspace 6.53 [5.43, 7.91]\\
CHIRPS &24.51&14.09&1.41&0.31&0.25&$30.4\%$ \enspace 7.44 [6.67, 8.25]\\
Background (prior) &20.80&14.94&7.73&0.52&0.52&$17.9\%$ \enspace 3.72 [3.45, 4.00]\\

\bottomrule
\end{tabular}
\end{table*}

\subsection{More informative than interpolating the same gauges}\label{sec:idw}
\begin{figure*}[!t]
\centering\includegraphics[width=\textwidth]{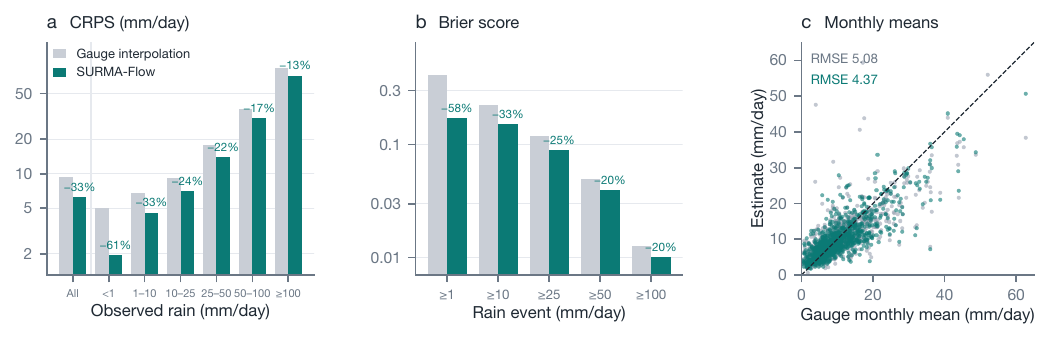}
\caption{\surma{} (green) against inverse-distance interpolation of the retained gauges (grey) at
withheld gauges. (a) CRPS, pooled and by observed rainfall intensity; for the single-valued
interpolation CRPS equals MAE. (b) Brier score for rain events above five thresholds. Percentages
give the reduction achieved by \surma{}; both panels use logarithmic axes. (c) Monthly means at 962
station-months.}
\label{fig:idw}
\end{figure*}

A generative analysis is only worth its cost if it adds something to simple interpolation of the
gauges it assimilates. We estimated every withheld gauge from the retained original gauges by
inverse-distance-squared weighting (IDW, power fixed at two, no tuning) and scored it on the same
29,401 station-days (Fig.~\ref{fig:idw}, Table~\ref{tab:idw}). IDW returns one value per gauge and
day, so its CRPS equals its mean absolute error and its probability of a rain event is zero or one.

The \surma{} ensemble is much the better description of rainfall at an unobserved gauge. Its CRPS
is 6.26~$\mmday$ against 9.33 for IDW, 33\% lower, and it is lower in every intensity bin, from
61\% below 1~$\mmday$ to 13\% above 100~$\mmday$. The Brier score is lower at every threshold: by
58\% for rain or no rain (1~$\mmday$), 33\% at 10~$\mmday$, 25\% at 25~$\mmday$ and 20\% at 50 and
100~$\mmday$. Monthly means are also closer to gauges (RMSE 4.37 against 5.08~$\mmday$, 14\% lower).
The ensemble is under-dispersive (Section~\ref{sec:short}), yet a narrow distribution centred near
the truth scores far better than a single value.

As a single-valued daily estimate the ensemble mean is close to IDW. Its RMSE is 17.07 against
18.03~$\mmday$ (paired gain 0.96, 95\% interval 0.55--1.45), and that gain comes from the 20
withheld gauges whose nearest retained gauge is within 6~km (17.1 against 22.7~$\mmday$); beyond
6~km the two are equal. In this dense network the benefit of \surma{} over interpolation is
therefore the probabilistic information and the monthly means, not the daily point value.

\begin{table}[!t]
\centering\small
\caption{\surma{} and gauge interpolation (IDW) at withheld gauges, 29,401 station-days. CRPS, RMSE
and MAE in $\mmday$. For \surma{}, RMSE and MAE are those of the ensemble mean.}
\label{tab:idw}
\setlength{\tabcolsep}{4pt}\footnotesize
\begin{tabular}{@{}lrrr@{}}
\toprule
Score & IDW & \surma{} & Change\\
\midrule
CRPS &9.33&6.26&$-33\%$\\
Brier, $\geq1$~$\mmday$ &0.415&0.173&$-58\%$\\
Brier, $\geq10$~$\mmday$ &0.225&0.152&$-33\%$\\
Brier, $\geq25$~$\mmday$ &0.119&0.090&$-25\%$\\
Brier, $\geq50$~$\mmday$ &0.050&0.039&$-20\%$\\
Brier, $\geq100$~$\mmday$ &0.0128&0.0102&$-20\%$\\
Monthly-mean RMSE &5.08&4.37&$-14\%$\\
\midrule
Daily RMSE &18.03&17.07&$-5\%$\\
Daily MAE &9.33&9.03&$-3\%$\\
\bottomrule
\end{tabular}
\end{table}

\subsection{The improvement holds across the country}
\begin{figure*}[!t]
\centering\includegraphics[width=\textwidth]{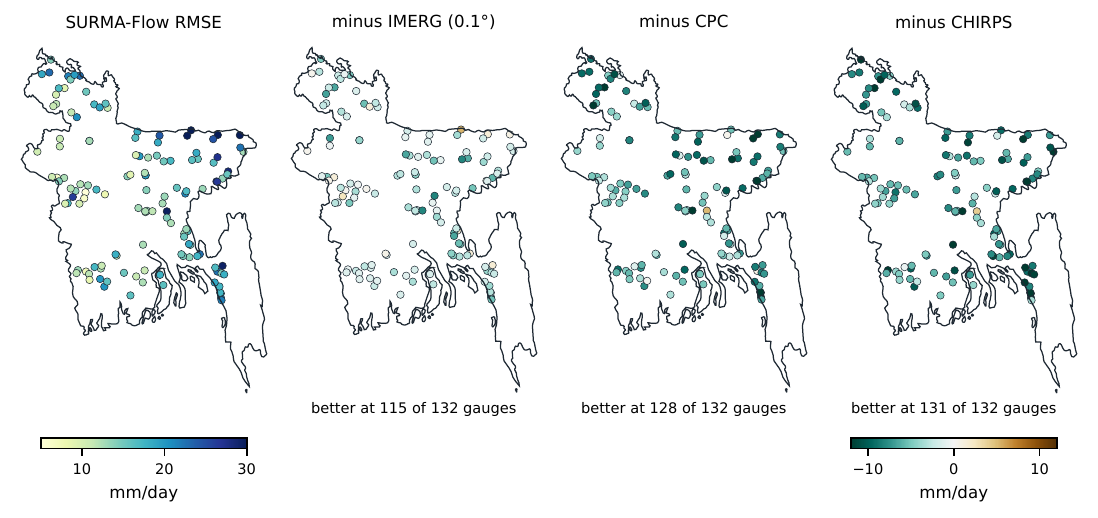}
\caption{Skill at each withheld gauge over all scored days. Left: \surma{} daily RMSE. The remaining
panels show RMSE difference, \surma{} minus native $0.1^\circ$ IMERG, same-day CPC and CHIRPS
(left to right); green marks gauges where \surma{} is more accurate.}
\label{fig:stationmaps}
\end{figure*}

Pooled scores could hide a few dominant stations, so Fig.~\ref{fig:stationmaps} maps the comparison
gauge by gauge over the full archive. \surma{} has a lower RMSE than native IMERG at 115 of 132 gauges
(87\%), than CPC at 128 and than CHIRPS at 131, and the lowest RMSE of all five gridded estimates at
110 gauges (83\%). The median per-gauge RMSE reduction is 2.0~$\mmday$ against IMERG, 5.8 against
CPC and 6.9 against CHIRPS. The gain is found in every region, and the 17 gauges where IMERG is
more accurate are scattered across the country rather than concentrated in one area.

\subsection{The improvement holds through the whole test period}
\begin{figure*}[!t]
\centering\includegraphics[width=\textwidth]{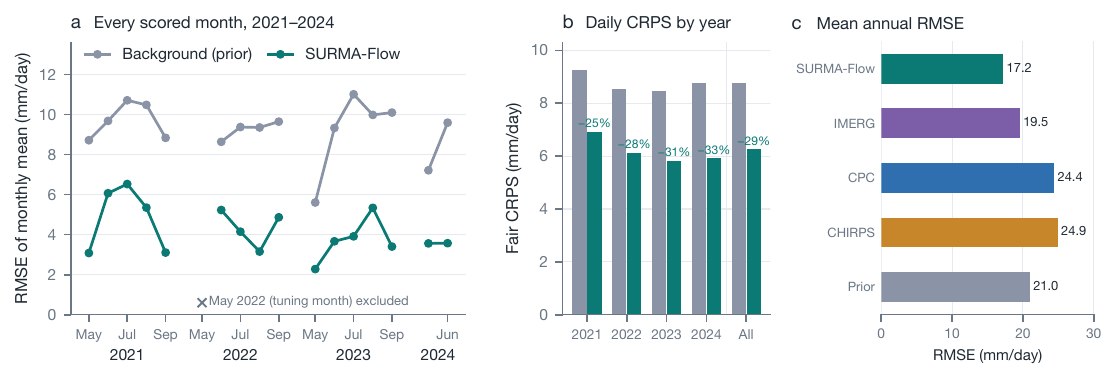}
\caption{Skill through the test period at withheld gauges. (a) RMSE of monthly-mean rainfall for
each scored month through June 2024. (b) Daily fair CRPS by year for the prior (grey) and \surma{} (green), with the
percentage reduction from assimilation. (c) Daily RMSE averaged over 2021--2024 (equal year weights), with native $0.1^\circ$ IMERG.}
\label{fig:fullperiod}
\end{figure*}

Figure~\ref{fig:fullperiod} and Table~\ref{tab:years} break the archive down in time. The analysis
has a lower monthly-mean RMSE than the background in all 16 scored months, typically by half
(for example 9.3 to 3.7~$\mmday$ in June 2023). At the daily scale, CRPS falls by 25\% in 2021, 28\%
in 2022, 31\% in 2023 and 33\% in 2024. \surma{} has the lowest daily RMSE of all five estimates in
each of the four years: 17.7, 16.6, 16.3 and 18.1~$\mmday$ against
19.4, 18.2, 19.3 and 21.3 for native IMERG. Its correlation with gauges rises from 0.59 in 2021 to 0.74 in
2024. Skill therefore does not depend on one favourable season. \rev{Pooled by calendar month over
all scored years (Table~\ref{tab:years}), \surma{} has the lowest daily RMSE of the five estimates in
every month, from 13.8~$\mmday$ in May to 19.0 in June (IMERG 16.3 and 22.5), and removes the
$+6$ to $+9$~$\mmday$ wet bias of the background in every month (bias $-0.6$ to $+0.1$). The RMSE of
monthly means is halved or better in every calendar month (3.0--5.0 against 7.3--10.4~$\mmday$).}

\begin{table*}[!t]
\centering\small
\caption{\rev{Withheld-gauge scores by calendar month, pooled over all scored years (2021--2024; years
per month in Table~\ref{tab:coverage}). Background / \surma{} daily RMSE, MAE and bias, the daily
RMSE of the existing products, and the RMSE of station-month means. Errors in $\mmday$. Pooled RMSE
is recomputed from all station-days (or station-months) in each month.}}
\label{tab:years}
\setlength{\tabcolsep}{2.2pt}\footnotesize
\begin{tabular}{@{}lrcccccccc@{}}
\toprule
 & & \multicolumn{3}{c}{Daily, background / \surma{}} & \multicolumn{3}{c}{Daily product RMSE} & \multicolumn{2}{c}{Monthly-mean RMSE}\\
\cmidrule(lr){3-5}\cmidrule(lr){6-8}\cmidrule(l){9-10}
Month & Station-days & RMSE & MAE & Bias & IMERG ($0.1^\circ$) & CPC & CHIRPS & Station-months & Bg / \surma{}\\
\midrule
May &5,549&16.92 / 13.83&11.34 / 6.15&$+6.14$ / $-0.60$&16.25&22.60&24.15&179&7.29 / 3.02\\
June &7,200&23.21 / 19.04&16.28 / 10.20&$+7.36$ / $-0.38$&22.52&26.98&26.73&240&9.32 / 4.76\\
July &5,611&21.22 / 17.64&15.74 / 9.44&$+8.60$ / $-0.37$&19.66&22.02&24.93&181&10.39 / 5.00\\
August &5,611&22.46 / 18.29&16.49 / 10.46&$+8.30$ / $-0.35$&20.26&24.74&25.54&181&9.95 / 4.72\\
September &5,430&18.66 / 15.32&14.41 / 8.49&$+8.37$ / $+0.10$&15.97&19.90&19.83&181&9.54 / 3.88\\
\midrule
\best All scored &29,401&20.80 / 17.07&14.94 / 9.03&$+7.73$ / $-0.32$&19.32&23.60&24.51&962&9.36 / 4.37\\
\bottomrule
\end{tabular}
\end{table*}

\subsection{Monthly and seasonal rainfall}
\begin{figure*}[!t]
\centering\includegraphics[width=\textwidth]{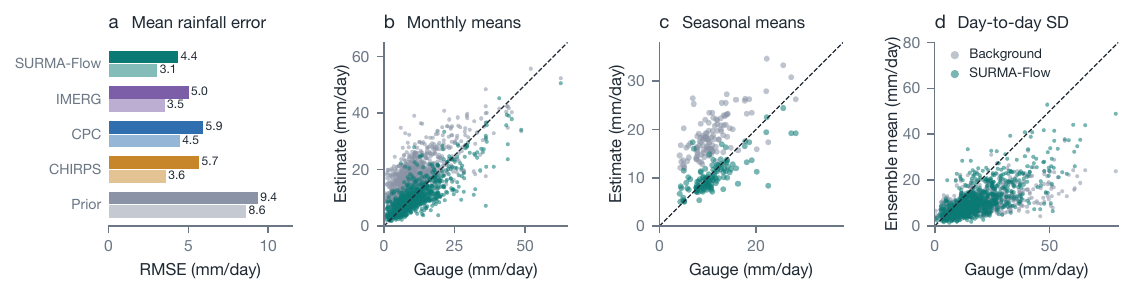}
\caption{Rainfall at longer time scales, withheld gauges. (a) RMSE of calendar-month means (dark)
and complete May--September means (light) for every estimate, on identical station-periods; IMERG
is the native $0.1^\circ$ product.
(b, c) Station-month and complete-season means against gauges for the prior (grey) and \surma{}
(green). (d) Within-month standard deviation of daily rainfall. Dashed lines mark equality.}
\label{fig:timescales}
\end{figure*}

Applications such as water budgeting depend on accumulated rainfall. Table~\ref{tab:temporal} and
Fig.~\ref{fig:timescales}a compare all five estimates on identical station-periods. \surma{} has the
lowest error at both scales. For calendar-month means (962 station-months in 16 months) its RMSE is
4.37~$\mmday$, 13\% below native IMERG (5.02), 23\% below CHIRPS (5.68) and 26\% below CPC (5.93). For
complete May--September means (120 station-seasons in 2021 and 2023) it is 3.06~$\mmday$ against 3.59
for CHIRPS, 3.52 for native IMERG and 4.47 for CPC. It also has the smallest bias at both scales
($-0.3$~$\mmday$ against $+1.3$ to $+3.0$). Relative to its own prior the RMSE of monthly and
seasonal means falls by more than half (Fig.~\ref{fig:timescales}b,c). Day-to-day variability
remains too small: the standard deviation of the daily ensemble mean is 63\% of that observed
(Fig.~\ref{fig:timescales}d), as expected of an ensemble mean and consistent with the heavy-rain
results below.

\begin{figure*}[!t]
\centering\includegraphics[width=0.90\textwidth]{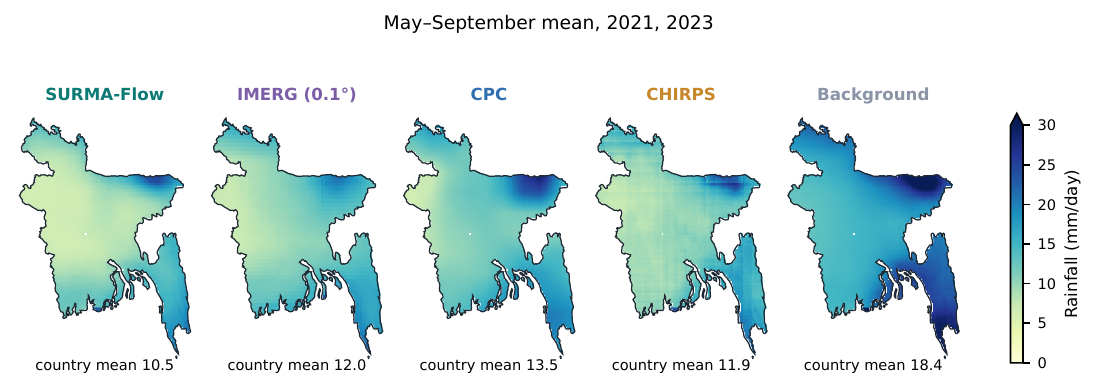}
\caption{May--September mean rainfall for the two complete scored seasons (2021 and 2023).
Model panels are means of daily ensemble means. Fields are masked to Bangladesh; country means are
area-weighted. IMERG is shown at its native $0.1^\circ$ resolution.}
\label{fig:seasonalmaps}
\end{figure*}

Figure~\ref{fig:seasonalmaps} shows the seasonal-mean fields. The analysis keeps the large-scale
pattern common to all products, the Sylhet maximum and the wet south-east coast, at full
$0.05^\circ$ resolution, and removes the widespread wet bias of the background (country mean 18.4 to
10.5~$\mmday$). Its country mean is lower than CHIRPS (11.9), IMERG (12.0) and CPC (13.5), consistent
with those products being wetter than the withheld gauges (Table~\ref{tab:products}).

\begin{table*}[!t]
\centering\small
\caption{Mean rainfall at withheld gauges at monthly and seasonal scales, all estimates on
identical station-periods. Errors in $\mmday$. Monthly means need at least 80\% of calendar days;
seasonal means need the complete May--September season (2021 and 2023).}
\label{tab:temporal}
\begin{tabular}{@{}lrrrrrrrr@{}}
\toprule
 & \multicolumn{4}{c}{Calendar month (962 station-months)} & \multicolumn{4}{c}{May--September (120 station-seasons)}\\
\cmidrule(lr){2-5}\cmidrule(l){6-9}
Estimate & RMSE & MAE & Bias & $r$ & RMSE & MAE & Bias & $r$\\
\midrule
\best \textbf{\surma{}} &\textbf{4.37}&\textbf{3.02}&$\mathbf{-0.32}$&\textbf{0.83}&\textbf{3.06}&\textbf{2.01}&$\mathbf{-0.31}$&\textbf{0.74}\\
IMERG ($0.1^\circ$) &5.02&3.71&1.45&0.79&3.52&2.70&1.32&0.69\\
CHIRPS &5.68&4.24&1.41&0.71&3.59&2.72&1.30&0.67\\
CPC (same day) &5.93&4.55&2.99&0.77&4.47&3.69&3.00&0.70\\
Background (prior) &9.36&8.24&7.73&0.75&8.63&8.07&7.89&0.69\\
\bottomrule
\end{tabular}
\end{table*}

\subsection{What assimilation adds, and probabilistic skill}
Table~\ref{tab:daily} isolates the effect of observation guidance by comparing the analysis with
the background, which shares the same network, predictors and noise model. Fair CRPS falls by
28.6\%, RMSE by 17.9\% and MAE by 39.6\%; correlation rises from 0.52 to 0.66 and the $+7.7$~$\mmday$
wet bias of the prior disappears. Both networks improve (BMD: CRPS 7.76 to 5.17; BWDB: 8.92 to
6.43~$\mmday$; Fig.~\ref{fig:calibration}a). The paired day-block bootstrap gives a CRPS gain of
2.51~$\mmday$ with a 95\% interval of 2.34--2.69 (3-day blocks) or 2.31--2.71 (7-day blocks), so
the gain is far outside sampling variability. For reference, at the gauges that \emph{were}
assimilated the analysis RMSE is 13.6~$\mmday$; the withheld-gauge value of 17.1 is the honest
measure of accuracy away from observations.

Assimilation also improves the prediction of rain events at every threshold
(Table~\ref{tab:thresholds}). The Brier score falls at all five thresholds, by 40\% at
10~$\mmday$ and by 7\% at 100~$\mmday$, and the critical success index of the ensemble mean rises
from 0.35 to 0.47 at 10~$\mmday$ and from 0.06 to 0.16 at 100~$\mmday$.

\begin{table}[!t]
\centering\small
\caption{Effect of assimilation at withheld gauges (29,401 station-days). Error and spread in
$\mmday$. The CRPS gain interval is from 3-day blocks.}
\label{tab:daily}
\setlength{\tabcolsep}{4pt}\footnotesize
\begin{tabular}{@{}lrrr@{}}
\toprule
Metric & Background & \surma{} & Change\\
\midrule
Fair CRPS &8.768&6.258&$-28.6\%$\\
\quad paired gain [95\%] & \multicolumn{3}{r}{2.51 [2.34, 2.69]}\\
RMSE &20.795&17.070&$-17.9\%$\\
MAE &14.939&9.026&$-39.6\%$\\
Bias &7.732&$-0.325$& \\
Correlation &0.525&0.657& \\
Spread &17.902&10.118& \\
Spread/RMSE (ideal 1) &0.861&0.593& \\
90\% coverage (ideal 0.90) &0.843&0.727& \\
\bottomrule
\end{tabular}
\end{table}

\begin{table}[!t]
\centering\small
\caption{Rain-event verification at withheld gauges, background / \surma{}. The Brier score (lower
is better) uses the ensemble exceedance probability; the critical success index (CSI, higher is
better) uses the ensemble mean.}
\label{tab:thresholds}
\setlength{\tabcolsep}{4pt}\footnotesize
\begin{tabular}{@{}rrcc@{}}
\toprule
Threshold ($\mmday$) & Events & Brier score & CSI\\
\midrule
1 &13,650&0.251 / 0.173&0.48 / 0.53\\
10 &8,397&0.252 / 0.152&0.35 / 0.47\\
25 &4,147&0.129 / 0.090&0.30 / 0.35\\
50 &1,615&0.046 / 0.039&0.19 / 0.25\\
100 &363&0.0109 / 0.0102&0.06 / 0.16\\
\bottomrule
\end{tabular}
\end{table}

\subsection{Where SURMA-Flow falls short: calibration and heavy rain}\label{sec:short}
Two weaknesses are clear in the current system.

\begin{figure*}[!t]
\centering\includegraphics[width=0.76\textwidth]{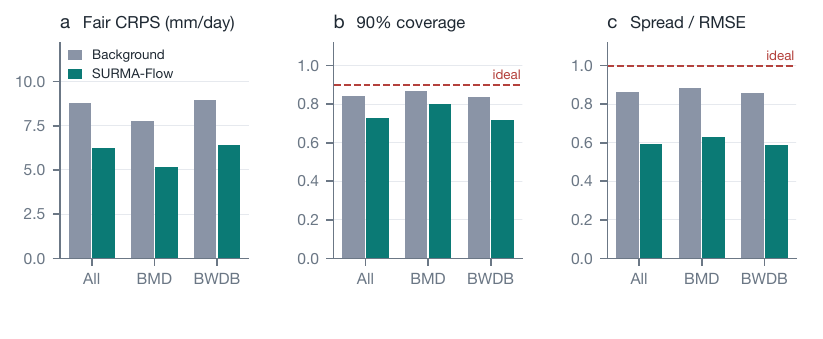}
\caption{(a) Fair CRPS, (b) 90\% interval coverage and (c) spread/RMSE at withheld gauges, pooled
and by network. Grey: prior; green:
\surma{}.}
\label{fig:calibration}
\end{figure*}

\begin{figure*}[!t]
\centering\includegraphics[width=\textwidth]{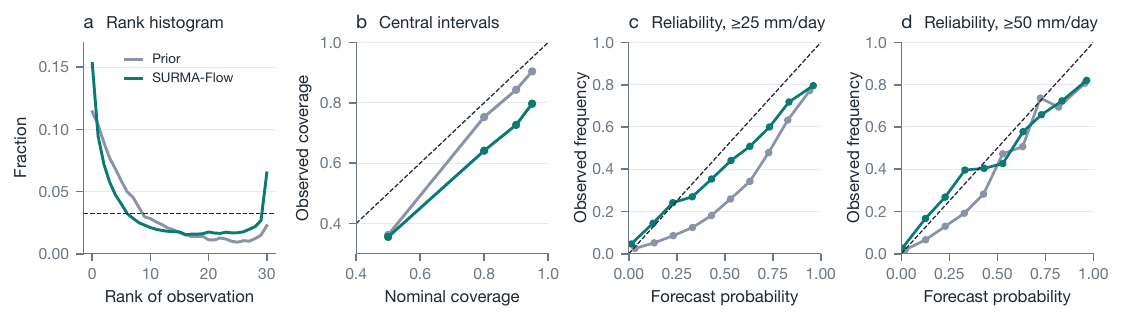}
\caption{Ensemble calibration at withheld gauges (29,401 station-days). (a) Rank of the observation
within the 30 members, ties randomised; the dashed line is the ideal. (b) Observed against nominal
coverage of central intervals. (c, d) Reliability of the probability of exceeding 25 and
50~$\mmday$; bins with fewer than 20 station-days are omitted.}
\label{fig:rankhist}
\end{figure*}

\paragraph{The ensemble is too narrow} Assimilation shrinks the spread faster than the error.
Spread/RMSE falls from 0.86 to 0.59 and coverage of the central 90\% interval from 84\% to 73\%
(80\% at BMD gauges, 72\% at BWDB; Fig.~\ref{fig:calibration}b,c). Coverage is the same in every
year \rev{(72--75\% in each of 2021--2024)}, so this is a systematic property of the system and not a sampling
effect. Figure~\ref{fig:rankhist} shows its form. The rank histogram is U-shaped: the observation
falls below every member on 15\% of station-days and above every member on 7\%, against an ideal
3\% each. Central intervals are too narrow at every level (36\%, 64\%, 73\% and 80\% observed for
nominal 50\%, 80\%, 90\% and 95\%). Heavy-rain probabilities are over-confident at the high end:
when the ensemble gives 96\% probability of exceeding 25~$\mmday$, the event occurs 80\% of the
time. Reliability is nonetheless closer to the diagonal than for the prior at 25~$\mmday$, and
CRPS improves because the gain in accuracy outweighs the loss of spread.

\begin{figure*}[!t]
\centering\includegraphics[width=\textwidth]{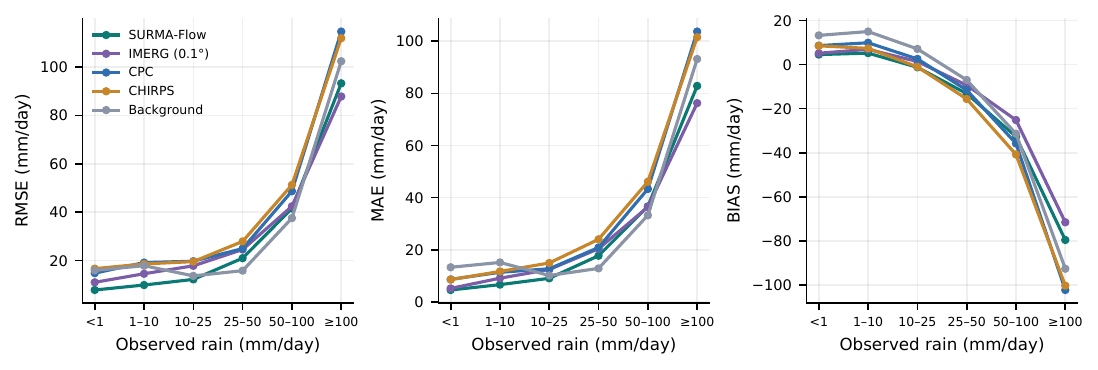}
\caption{RMSE, MAE and bias (left to right) by observed rainfall intensity for all five estimates at
withheld gauges, on identical station-days in each bin. IMERG is the native $0.1^\circ$ product;
all axes are linear.}
\label{fig:productintensity}
\end{figure*}

\paragraph{Heavy rain is underestimated} Table~\ref{tab:intensity} and
Fig.~\ref{fig:productintensity} stratify errors by observed rainfall. Most of the overall gain
comes from dry and light-rain days, where the prior's wet bias is removed: MAE falls from 13.3 to
4.5~$\mmday$ below 1~$\mmday$ and from 15.1 to 6.6 for 1--10~$\mmday$. For 25--100~$\mmday$ the
analysis is \emph{worse} than its own prior (CRPS 14.0 against 10.1 for 25--50~$\mmday$): the prior's
wet bias partly offsets its underestimation of heavy rain, and the analysis has both a larger dry
bias and a smaller spread in these bins. Above 100~$\mmday$ both are low by about 80--90~$\mmday$,
with the analysis better.

The same stratification for the existing products puts this in context
(Fig.~\ref{fig:productintensity}). Every product underestimates heavy rain: above 100~$\mmday$ the
bias is $-72$~$\mmday$ for native IMERG, $-80$ for \surma{} and about $-100$ for CPC and CHIRPS. \surma{}
has lower RMSE than IMERG, CPC and CHIRPS in five of the six intensity bins, by a wide margin
below 25~$\mmday$ (for example 9.9 against 14.6~$\mmday$ for IMERG at 1--10~$\mmday$) and narrowly
at 25--100~$\mmday$ (21.0 against 24.6, and 41.6 against 42.4). Above 100~$\mmday$ native IMERG is
better (87.8 against 93.2~$\mmday$, 363 station-days). Heavy-rain underestimation is therefore a
limitation shared with the input products, and is larger than for native IMERG in the heaviest bin.

\begin{table*}[!t]
\centering\small
\caption{Scores by observed rainfall intensity at withheld gauges inside Bangladesh, background /
\surma{}, in $\mmday$.}
\label{tab:intensity}
\begin{tabular}{@{}lrcccc@{}}
\toprule
Observed ($\mmday$) & $n$ & Fair CRPS & MAE & Bias & 90\% coverage\\
\midrule
$[0,1)$ &15,751&6.24 / 1.94&13.27 / 4.54&$+13.3$ / $+4.5$&0.82 / 0.71\\
$[1,10)$ &5,253&8.26 / 4.58&15.12 / 6.60&$+15.0$ / $+5.2$&0.92 / 0.92\\
$[10,25)$ &4,250&6.84 / 7.01&10.10 / 9.03&$+7.1$ / $-1.2$&0.96 / 0.80\\
$[25,50)$ &2,532&10.11 / 14.01&12.84 / 17.70&$-7.0$ / $-13.2$&0.88 / 0.58\\
$[50,100)$ &1,252&26.07 / 30.34&33.21 / 36.64&$-31.4$ / $-32.7$&0.54 / 0.35\\
$\geq100$ &363&79.27 / 71.97&93.20 / 82.88&$-92.7$ / $-79.6$&0.17 / 0.18\\
\bottomrule
\end{tabular}
\end{table*}

\subsection{Is the fine-scale detail in the right place?}\label{sec:subgrid}
A $0.05^\circ$ grid does not by itself mean $0.05^\circ$ skill. To test whether the structure below
the $0.4^\circ$ satellite footprint is correctly located, we compare two departures at each withheld
gauge: the gauge value minus a coarse reference, and the analysis value minus its own $0.4^\circ$
block mean (Table~\ref{tab:subgrid}). The analysis has positive located skill for all three
references, with a correlation of 0.12--0.15 against 0.06--0.08 for the prior, so assimilation
roughly doubles it. The skill is small in absolute terms: including the analysed sub-footprint
detail reduces the mean square error by 1.4--2.2\% compared with using none, and the ensemble mean
carries only about 2\% of the observed sub-footprint variance. Most of the accuracy of \surma{}
therefore comes from scales of $0.4^\circ$ and larger. The finer detail is weakly informative on
average and should not be read as resolved rainfall at 5~km.

\begin{table}[!t]
\centering\small
\caption{Located skill below the $0.4^\circ$ footprint at withheld gauges (29,401 station-days),
prior / \surma{}, for three choices of the coarse reference removed from the gauge value. MSE skill
is relative to assuming no sub-footprint structure.}
\label{tab:subgrid}
\setlength{\tabcolsep}{4pt}\footnotesize
\begin{tabular}{@{}lccc@{}}
\toprule
Coarse reference & Correlation & MSE skill & Sign agreement\\
\midrule
IMERG ($0.4^\circ$) &0.08 / 0.15&0.004 / 0.022&0.52 / 0.54\\
CPC &0.06 / 0.13&0.001 / 0.016&0.51 / 0.55\\
CHIRPS &0.07 / 0.12&0.004 / 0.014&0.51 / 0.53\\
\bottomrule
\end{tabular}
\end{table}

\subsection{An example day}
\begin{figure*}[!t]
\centering\includegraphics[width=\textwidth]{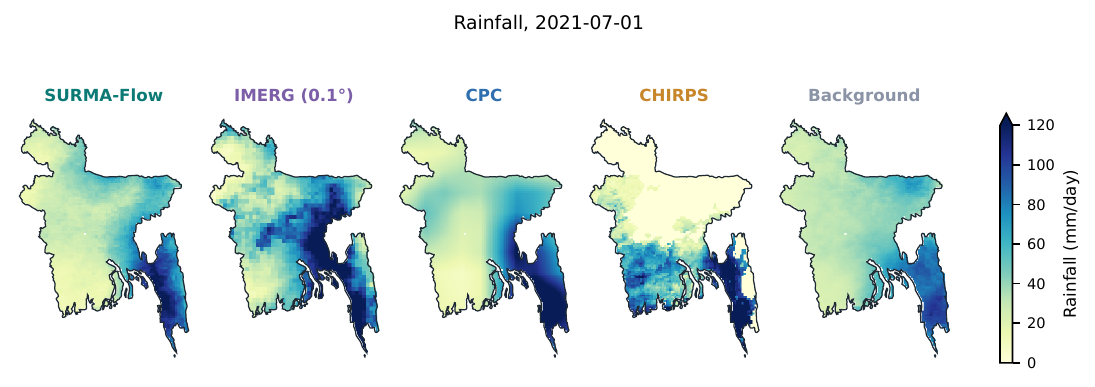}
\caption{Rainfall on 1 July 2021. Model panels are ensemble means; IMERG is the native $0.1^\circ$
product, while assimilation uses $0.4^\circ$ area means. The day was chosen on the wider
model domain for its high fine-scale activity and is not a random sample.}
\label{fig:case}
\end{figure*}

Figure~\ref{fig:case} shows 1 July 2021, with intense rainfall in the east and along the
south-east coast. Guided by gauges and $0.4^\circ$ IMERG area means, the analysis dries much of
the centre and west and retains a coastal maximum. Native $0.1^\circ$ IMERG shows stronger rain
across the east, while CHIRPS places more rain in the south. This is an illustration; the evidence
for skill is the withheld-gauge verification above.

% =====================================================================
\section{Discussion}\label{sec:discussion}
% =====================================================================
\subsection{Why the approach works}
The results separate two effects. The conditional prior alone is not competitive: it is wet-biased
and less accurate than IMERG at gauges. Its value is as a carrier of spatial structure. Given
observations, the sampler finds fields that are plausible under the prior and consistent with gauges
and satellite means, and the result is better than every input: better than CPC, which conditions
it; than CHIRPS, which it was trained to reproduce; and than IMERG, which it assimilates. The gain
over IMERG shows that gauge information is spread to unobserved locations in a useful way, since the
verification gauges were not assimilated. The gain over the background is present in every year and in both networks, and is not tied to one season.

Because observations enter only through the likelihood, the same trained network can assimilate a
different gauge set, a different satellite product or footprint, or no observations at all. This is
what makes a long historical record feasible: the gauge network is not constant over 2000--2025, and a model that took gauges as inputs would need retraining for each configuration.

\subsection{Independence and scope of the comparison}\label{sec:independence}
``Withheld'' means excluded from \surma{}'s likelihood, not from every product. CPC Unified is a
pure gauge analysis, CHIRPS incorporates station records, and IMERG Final is scaled to a monthly
gauge analysis, so any of them may have used the verification gauges while \surma{} did not. How
much this matters is not known. We could not obtain dated station inventories for the three
products, so none of the 132 gauges could be confirmed as an input to, or absent from, any of them. The scores give no sign of a large effect: CPC is no more accurate at BMD gauges, which
are the more likely to be exchanged internationally, than at BWDB gauges (RMSE 23.6~$\mmday$ at
both; correlation 0.31 and 0.36), and the ranking of products is the same for both networks
(the BMD and BWDB columns of Fig.~\ref{fig:products}).

Three caveats run the other way. First, the products are also inputs to \surma{}: IMERG is
assimilated, CPC conditions the prior and CHIRPS is the training target. Gauge information can reach
\surma{} through them, so the comparison measures value added to those inputs, not skill against
independent truth. Second, products differ in resolution and daily accumulation window, and IMERG
is scored at its native $0.1^\circ$ resolution although assimilated as $0.4^\circ$ area means. Third, withheld gauges have a retained neighbour about 11~km away, so the
results describe interpolation inside a well-observed network, not performance in data-sparse
regions or under network thinning. Against interpolation of the same gauges (Section~\ref{sec:idw}) the advantage of \surma{} in
this dense network is its ensemble, which is far more informative than a single interpolated
value; whether the advantage extends to the point estimate where gauges are sparse is the main
open question.

\subsection{Limitations and next steps}
\begin{itemize}
\item \textbf{Calibration.} The analysis ensemble is under-dispersive, as also reported for
 diffusion-based station assimilation \citep{manshausen2025}. Observation-error inflation, guidance
 strength and prior temperature should be tuned for coverage on separate selection data.
\item \textbf{Heavy rain.} Underestimation above 25~$\mmday$ limits use for flood-relevant
 extremes, which are the events of greatest concern in this region \citep{fahad2024}. All the
 products compared share it. Likely contributors are the CHIRPS intensity distribution inherited
 by the prior and the smoothing implied by $0.4^\circ$ satellite means and clustered gauges; these
 have not been tested separately.
\item \textbf{Effective resolution.} Located skill below $0.4^\circ$ is small
 (Section~\ref{sec:subgrid}). The grid spacing is 5~km, but the resolved scale is closer to that of
 the satellite footprint and the gauge spacing.
\item \textbf{Coverage.} The evaluated archive covers wet-season months through June 2024;
 it excludes the dry season, July--September 2024 and 2025.
\item \textbf{Attribution.} The background-versus-analysis design does not isolate the contributions
 of the residual formulation, super-observations, error inflation or gradient spreading.
\item \textbf{Provenance.} The checkpoint and its statistics file match the recorded hashes. The
 statistics file used when super-observation representativeness errors were prepared is not
 recorded in the archived manifests.
\end{itemize}

% =====================================================================
\section{Conclusions}
% =====================================================================
\surma{} combines a conditional rectified-flow prior with gauge and satellite guidance to produce a
30-member, $0.05^\circ$ daily rainfall analysis for Bangladesh without using the assimilated observations in
training. Evaluated on the whole generated test archive at 132 withheld gauges, it is more accurate
than native $0.1^\circ$ IMERG, CPC and CHIRPS on identical station-days (RMSE lower by 12\%, 28\% and 30\%), even
though those products use gauge data that may include the verification gauges and \surma{} does not, most
accurate at 83\% of gauges and in each of the four years, and consistently better than its own
prior in every year and month scored (CRPS $-28.6\%$, 95\% interval of the gain 2.34--2.69~$\mmday$).
Monthly and seasonal means are closer to gauges than those of any existing product, and the ensemble
is far more informative than direct interpolation of the gauges it assimilates (CRPS 33\% lower,
Brier scores 20--58\% lower). Skill comes mainly from scales of $0.4^\circ$ and larger; located skill
below that scale is positive but small. The ensemble is too
narrow and heavy rain is underestimated, as in every product compared. Calibrating the spread
and extending the archive through 2025 are the steps
required before the long-record BRISHTI-05 product is released.

\section*{Code and data availability}
\sloppy
Code is at \url{https://github.com/afahadabdullah/BDhighresDA}: training configuration, sampler,
observation operators, evaluation and figure scripts. Scores in this paper come from the Bangladesh-only evaluation of the full saved archive
(\code{paper1_updated_evidence_v2} in the repository). Figures are built by
\code{scripts/95_build_paper1_restructured_figures.py}, with original summary numbers in
\code{figures/restructured_numbers.json}. Native IMERG comparisons use the script 96 exports
in \code{paper1_native_imerg} and \code{scripts/110_build_native_imerg_paper_figures.py}; their
figures and summary numbers are in \code{figures_native_imerg}. CHIRPS, CPC, ERA5 and IMERG are available from
their providers; BMD and BWDB gauge data are subject to provider access conditions. No public
checkpoint or result DOI has been released yet.

\section*{Acknowledgements}
We acknowledge the CHIRPS, CPC, ERA5, IMERG, BMD and BWDB data providers.

% =====================================================================
\appendix
\section{Training implementation}\label{app:training}
\begin{figure}[!t]
\centering\includegraphics[width=\columnwidth]{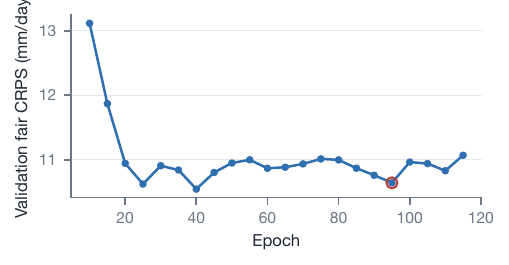}
\caption{\rev{Fair CRPS on 15 fixed July validation cases (2019--2020, eight members) during training
of the prior. The circle marks epoch~95, which is the evaluated checkpoint.}}
\label{fig:training}
\end{figure}

The U-Net uses base width 96, channel multipliers $(1,2,3,4)$, two residual blocks per level, four
attention heads at $16\times16$ and $32\times32$, dropout 0.2 and multi-resolution conditioning.
The configuration specifies 150 epochs, batch size 32, learning rate $1.5\times10^{-4}$, weight
decay 0.01, 2,000 warm-up steps, gradient-norm cap one, seed zero and EMA decay 0.9995.
Interpolation times follow a clipped logit-normal distribution. Wet-day sampling uses quantile 0.90
and wet-component fraction 0.35; wet-crop probability is 0.50 at crop quantile 0.95 with up to eight
attempts. Crops are $128\times128$ with minimum valid fraction 0.3. Validation starts at epoch 10
and runs every five epochs on up to 15 July cases (quantile strata 0.01--0.99, eight members, 30
steps). The transform constants are $\mu_P=1.0117305580$ and $\sigma_P=2.0271154492$. Conditioning
dropout is zero, so no unconditional branch is used. The validation score is lowest at epoch 40 (10.55~$\mmday$) and varies between 10.5 and
11.1~$\mmday$ from epoch 25 to the last recorded epoch, 115 (Fig.~\ref{fig:training}), so the prior
is not sensitive to the stopping epoch. The evaluated checkpoint is the \rev{epoch-95 state (validation CRPS 10.64~$\mmday$)} with
exponential-moving-average weights, selected on this sampled validation CRPS and verified against
the hash in Appendix~\ref{app:repro}.

\section{Observation and sampling settings}\label{app:contract}
\begin{table*}[!t]
\centering\small
\caption{Archived settings of the evaluated profile (\code{dense_s6_bwdb_r4}). Standard deviations
are in transformed units.}
\begin{tabular}{@{}lr@{}}
\toprule
Setting & Value\\
\midrule
Gauge clustering mesh & $0.25^\circ$\\
Gauge operator & bilinear point sampling in $\mmday$\\
Gauge measurement SD &0.10\\
Gauge representativeness SD, 2021 / 2022 / 2023 / 2024 &0.5932 / 0.5442 / 0.4812 / 0.4658\\
Variance multiplier for unmerged \code{BWDB_} records &4\\
Gauge spreading SD / $\gamma_g$ &6 cells / 0.01\\
IMERG footprint / stride &$0.4^\circ$ / 1\\
IMERG measurement / representativeness SD &0.35 / 0.10\\
IMERG perturbation correlation length &0.75 coarse cells\\
IMERG $\gamma_s$ / variance multiplier &0.001 / 1\\
Huber threshold / prior temperature &3 / 1\\
Members / Heun steps &30 / 50\\
Langevin correctors, analysis / background &2 / 0\\
Guidance window / norm cap &$\tau=0.10$--$0.999$ / 200\\
\bottomrule
\end{tabular}
\end{table*}
Assimilated gauge records number 163, 162, 161 and 157 in the four periods, of which 92, 87, 83 and
82 are unmerged BWDB records. Observations are perturbed per member; the likelihood uses diagonal
error variances. The four-fold variance inflation applies to records whose identifier keeps the
\code{BWDB_} prefix, not to merged super-observations. The super-observation mean at a cell centroid
is treated with the point operator, so $0.25^\circ$ is a clustering mesh and the mismatch
contributes to representativeness error.

\section{Flow--score conversion}\label{app:derivation}
For $p(\bm x_\tau\mid\bm x_1)=\mathcal N(\tau\bm x_1,(1-\tau)^2\bm I)$ the marginal score is
\begin{equation}
 \nabla_{\bm x_\tau}\log p_\tau(\bm x_\tau\mid\bm c)
 =-\frac{\bm x_\tau-\tau\,\E[\bm x_1\mid\bm x_\tau,\bm c]}{(1-\tau)^2}.
\end{equation}
Inserting Eq.~\eqref{eq:clean} gives the prior score in terms of the velocity,
\begin{equation}
 \bm s_\theta(\bm x_\tau,\tau\mid\bm c)=-\frac{\bm x_\tau-\tau\bm u_\theta}{1-\tau}
 \Leftrightarrow
 \bm u_\theta=\frac{\bm x_\tau+(1-\tau)\bm s_\theta}{\tau}.
 \label{eq:score}
\end{equation}
A score increment $\bm g$ therefore corresponds to a velocity increment $(1-\tau)\bm g/\tau$, the
factor in Eq.~\eqref{eq:guided}. The identity is exact for ideal conditional expectations on the
linear path; it does not remove errors from learning, integration, the clean-state likelihood
approximation, gradient spreading or the robust loss. Inverting the interpolant under a flat prior
gives $\operatorname{Var}(\bm x_1\mid\bm x_\tau)=(1-\tau)^2/\tau^2\,\bm I$, which motivates the
time-dependent term in Eq.~\eqref{eq:variance}.

\section{Score definitions}\label{app:scores}
For members $p_1,\ldots,p_M$ and gauge value $y$, the fair CRPS is
\begin{equation}
\begin{aligned}
 \operatorname{CRPS}_{\rm fair}
 ={}&\frac{1}{M}\sum_{m=1}^M|p_m-y|\\
 &-\frac{1}{2M(M-1)}\sum_{m=1}^M\sum_{n=1}^M|p_m-p_n| .
\end{aligned}
 \label{eq:crps}
\end{equation}
Headline scores pool station-days. Spread is the square root of the mean unbiased member variance;
spread/RMSE divides it by ensemble-mean RMSE with no $(M+1)/M$ or observation-noise correction.
Coverage is the fraction of reports between member quantiles 0.05 and 0.95. Paired uncertainty
averages background-minus-analysis CRPS within each day and resamples 3- or 7-day blocks within
contiguous date segments (10,000 resamples), without bridging seasonal gaps or the excluded month.
Monthly means require at least 80\% of calendar days per station; seasonal means require complete
May--September coverage and exclude 2022, leaving 2021 and 2023. Member indices are not coherent
trajectories across days, so no probabilistic score is reported for accumulated rainfall. For
thresholds $q$ the Brier score is
\begin{equation}
 \operatorname{BS}_q=\frac1N\sum_i\Bigl[\frac1M\sum_m\mathbf 1(p_{im}\ge q)-\mathbf 1(y_i\ge q)\Bigr]^2,
\end{equation}
and the critical success index uses ensemble-mean exceedances. For a single-valued estimate such
as IDW, the CRPS reduces to the mean absolute error and the exceedance probability in the Brier
score is zero or one. The interpolation baseline is
\begin{equation}
 \widehat y_i^{\rm IDW}(D)=
 \frac{\sum_{j\in\mathcal R_D}d_{ij}^{-2}y_j(D)}{\sum_{j\in\mathcal R_D}d_{ij}^{-2}},
\end{equation}
with $d_{ij}$ the great-circle distance and $\mathcal R_D$ the retained gauges reporting on day $D$.

\section{Bangladesh mask and gauge network}\label{app:mask}
\begin{figure*}[!t]
\centering\includegraphics[width=\textwidth]{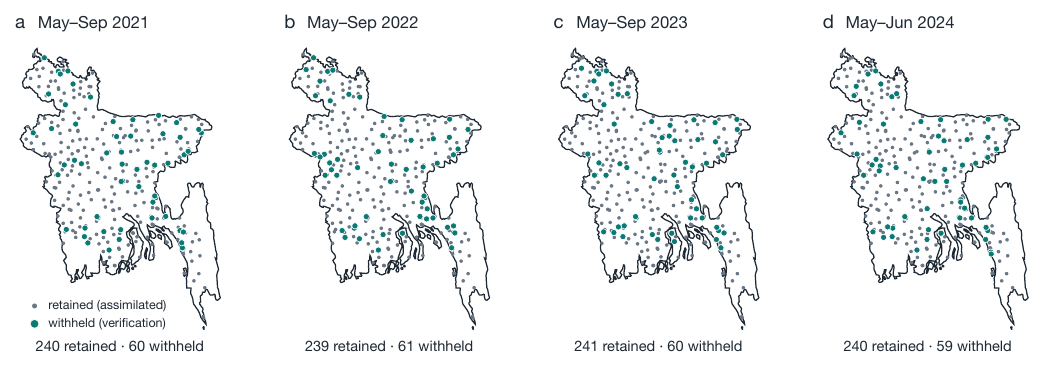}
\caption{Original gauges retained for assimilation (grey) and withheld for verification (green)
in each period. Withheld gauges are a median 11--12~km from the nearest retained gauge.}
\label{fig:network}
\end{figure*}

The verification region is the geoBoundaries ADM0 polygon \code{BGD-ADM0-71232402} (2015), including
holes and islands, with tolerance $10^{-9}$ degrees and no buffer. Station \code{BWDB_CL130}
($24.8756^\circ$N, $92.3661^\circ$E) lies outside it; its 214 station-days in 2023--2024 are
excluded, leaving 132 withheld gauges and 29,401 of 31,506 station-days once May 2022 is also
removed. All scores in this paper are computed from the saved 30-member ensembles and daily product
samples at those gauges, with no loss of sample between estimates. Map figures are masked and
clipped to the same polygon. Figure~\ref{fig:network} shows the retained and withheld gauges in
each period.

\FloatBarrier

\section{Reproducibility}\label{app:repro}
The evaluator checks checkpoint, transform, member count, observation settings, holdout metadata and
background-day offset. Checkpoint SHA-256:
\begin{center}\small\ttfamily a04a3d9ae9109f905e06c32bfd55252d\\af1229d17c98b404e265064b89f210ea\end{center}
Statistics-file SHA-256:
\begin{center}\small\ttfamily 96b4de3862d931e0b4dc9f2e895b944a\\3d696a90187b592782771e65d5a8ce07\end{center}
The main evaluation script applies the country filter to the original arrays, and the full-archive evidence script (\code{scripts/96_complete_updated_paper_evidence.py}) produced every score reported here. A legacy text
field in the product table names 1--10 May 2022 as the exclusion; the audited sample of 489 dates
confirms that all of May 2022 is excluded. The checkpoint and statistics files on the evaluation system match these hashes. The
super-observation preparation manifests do not record
which statistics file was used for transformed representativeness errors.

\begingroup
\small
\setlength{\bibsep}{4pt}

\endgroup
\end{document}